\documentclass[11pt]{article}

\usepackage{acl}

\usepackage{times}
\usepackage{latexsym}
\usepackage{amsthm}
\usepackage{xcolor}
\usepackage{float}
\usepackage{amsmath,amssymb,booktabs,graphicx}
\usepackage{fontawesome5}
\newtheorem{theorem}{Theorem}
\newtheorem{proposition}{Proposition}
\newtheorem{lemma}{Lemma}

\usepackage[T1]{fontenc}

\usepackage[utf8]{inputenc}

\usepackage{microtype}

\usepackage{inconsolata}

\definecolor{citecolor}{HTML}{0071BC}
\definecolor{linkcolor}{HTML}{ED1C24}
\hypersetup{colorlinks, citecolor=citecolor, linkcolor=linkcolor, bookmarks=false}

\title{First-to-Repeat Sampling (F2R):\\
Adaptive Majority Voting at a Fraction of the Cost}
\author{
Bar Alon\textsuperscript{1},
Din Alon\textsuperscript{2},
Lior Wolf\textsuperscript{1}
\\
\textsuperscript{1}Blavatnik School of Computer Science, Tel Aviv University
\\
\textsuperscript{2}Department of Electrical and Computer Engineering, Technion
\\
\texttt{baralon1@mail.tau.ac.il}
}

\begin{document}
\maketitle
\begin{abstract}
Majority voting, or self-consistency, samples $N$ rollouts per question and returns the
most frequent answer. The budget $N$ is fixed in advance and paid in full on every
question, including the many questions where the model returns the same answer again and again. We
study \textbf{first-to-repeat sampling} (\textbf{F2R}): draw rollouts one at a time and
stop the moment some answer appears twice, then return that answer. F2R needs \emph{no
threshold, no confidence estimate and no training}, and the question distribution sets the
budget. Across 15 benchmarks spanning math competitions, knowledge, medicine, reasoning
and vision, and 8 models from 4B to 120B parameters spanning four model
families and three architectures,
F2R stops after \textbf{2.64 rollouts and recovers 79.5\% of majority voting's improvement over pass@1, at 4\% of its cost}. Majority voting given three rollouts, slightly more
compute, captures only 48\%, because F2R spends two rollouts on questions the model has
already settled and three or more on questions it has not. We also analyse the rule exactly, which
identifies when stopping this early is safe and when it is not, and extends to the family
that stops at the $m$-th repeat: parity with 64-vote majority voting is reached at
$m{=}5$, using 11\% of its rollouts.
\end{abstract}
{\centering\hypersetup{pdfborder={0 0 0}}%
\href{https://github.com/Bar-A-94/F2R}{{\large\faGithub}\hspace{5pt}Code}\par}
\vspace{4pt}

\section{Introduction}

\begin{figure}
\centering
\includegraphics[width=\columnwidth]{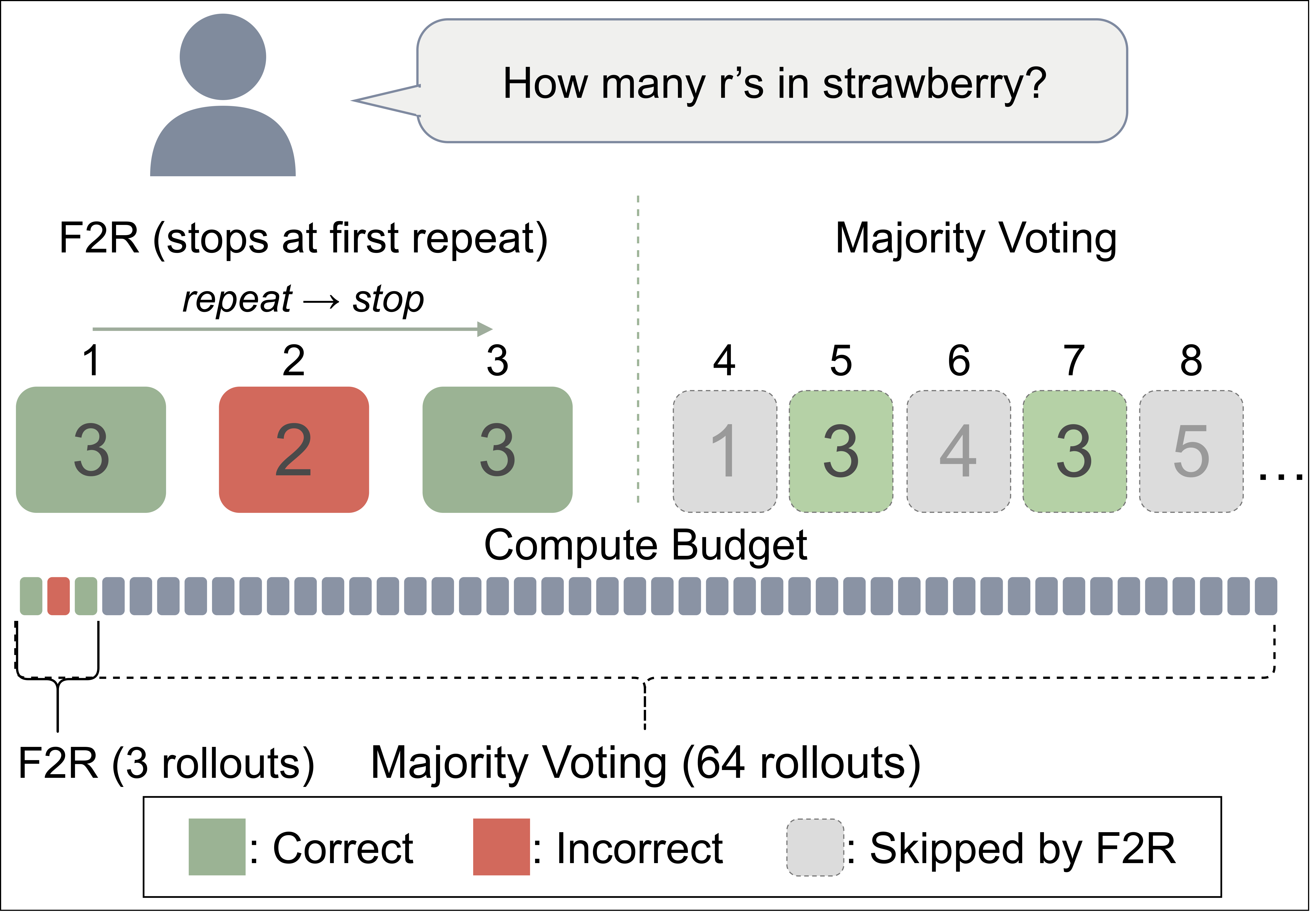}
\caption{First-to-repeat sampling. Rollouts are drawn one at a time until an answer appears
twice, and that answer is returned. Here the third rollout repeats the first, so F2R stops
after three, while majority voting draws all 64 regardless.}
\label{fig:teaser}
\end{figure}

Sampling several chain-of-thought rollouts and returning the plurality answer, known as
self-consistency \citep{wang2023selfconsistency}, is one of the most reliable ways to turn
inference compute into accuracy \citep{brown2024monkeys,snell2024scaling}. Its cost model,
however, is blunt: the budget $N$, typically 32 to 64 rollouts, is fixed in advance and
paid on every question, whether the model is torn between many candidate answers or
repeats the same answer from the first rollout on.

This paper analyses the simplest adaptive alternative we know of. \emph{First-to-repeat
sampling} (F2R) draws rollouts one at a time and stops the moment any answer has been seen
twice, returning that answer (Figure~\ref{fig:teaser}). The rule has no threshold, no confidence estimate and no
training, and the question itself decides how many rollouts it gets: two suffice when the
model is confident, while a spread of candidates automatically buys more.

The reason this is enough is an empirical fact about modern language models that we
measure directly: their answer distributions are extremely peaked, with the median question
producing only one or two distinct answers across 64 rollouts. A repeat therefore arrives
almost immediately, and it arrives on the answer majority voting would have chosen. This is the implicit premise of early-stopping methods \citep{aggarwal2023adaptive,li2024esc}.

\paragraph{Our main contributions.}
\begin{enumerate}
\item On 15 benchmarks and 8 open-weight models, F2R stops after $2.64$ rollouts and
captures $79.5\%$ of the accuracy that 64-vote majority voting adds over a single rollout, at
$4\%$ of its cost.
Majority voting given three rollouts, more than F2R uses, captures only
48\%, because F2R reallocates rollouts from questions the model has settled to questions it has not.
\item  Adaptive-Consistency (AC) \citep{aggarwal2023adaptive} at its published default needs
11.41 rollouts and ESC \citep{li2024esc} needs
4.39; F2R needs
2.64 and no hyperparameter at all.
\item The rule is exactly analysable, unlike the threshold and window heuristics it
competes with: its output law and expected cost are one-dimensional integrals, its cost has
a geometric tail, its agreement with majority voting is bounded below in closed form, and
its accuracy gap factorizes over the event that the two rules disagree, localizing any loss.
\item Stopping at the $m$-th repeat inherits the same analysis and traces a cost-accuracy
curve that dominates majority voting and window-based stopping at every matched budget to within $0.01$ points,
becoming on par with 64-vote majority voting at $m{=}5$, using
$11\%$ of its rollouts. A single integer spans the range from the cheapest useful rule to
full majority accuracy.
\end{enumerate}

\section{Related Work}
\label{sec:related}

\paragraph{Test-time scaling and self-consistency.}
Spending more compute at inference reliably improves reasoning
\citep{brown2024monkeys,snell2024scaling}, and the methods divide along two axes. One
selects among sampled candidates using a learned signal: reward models trained to score
answers \citep{cobbe2021gsm8k} drive best-of-$N$ reranking, and the model's own evaluations guide tree
search \citep{yao2023tot}, though gains are limited by verifier quality
\citep{stroebl2024flaws}. The other requires no extra model at all: self-consistency
\citep{wang2023selfconsistency} samples chain-of-thought rollouts \citep{wei2022cot} and
returns the plurality answer, with universal self-consistency extending the vote to
free-form outputs \citep{chen2023universal}. We work on this second axis, since it
needs only the model itself.

Recent work argues that sampling a fixed number of rollouts on every question is
increasingly wasteful as models improve \citep{loo2025losingedge}: when
a model already answers most questions correctly in a single pass, the extra rollouts are
near-copies and add little.
We verify the phenomenon at larger scale than previous reports, across 15 benchmarks and 8
models, and F2R acts on it without the difficulty estimate that the methods below require.

\paragraph{Adaptive stopping.}
A now-substantial line of work stops sampling once the vote looks settled.
Adaptive-Consistency (AC) \citep{aggarwal2023adaptive} maintains a Beta posterior over the
running vote and stops once the leader's posterior probability exceeds a threshold $C$;
Early-Stopping Self-Consistency (ESC) \citep{li2024esc} draws rollouts in aligned blocks of
$w$ and stops at the first block whose answers all agree, which F2R has necessarily already stopped on, since a unanimous block contains a repeat; others allocate budget by
estimated difficulty \citep[DSC;][]{wang2025penny}, by reasoning-path quality \citep{wan2025rasc},
or by response-level confidence \citep{aghazadeh2025cges,kim2026reliability, fu2025deepthinkconfidence}, exploiting the
finding that models carry usable information about their own reliability
\citep{kadavath2022know}; CISC \citep{taubenfeld2025cisc} uses such confidence to weight the vote. Every one of these rules needs something extra: a posterior, a
window length, a difficulty estimate or a confidence score. F2R is the boundary case of the
family and needs none of them, stopping at the very first collision, and it is also the
cheapest: it uses $2.64$ rollouts against ESC's $4.39$ and AC's $11.41$ at its published
default, while recovering most of what full majority voting adds (Section~\ref{sec:experiments}).
Table~\ref{tab:related} sets out what each method observes and what it requires.

\begin{table*}[t]
\centering\small
\setlength{\tabcolsep}{5pt}
\begin{tabular}{@{}lllll@{}}
\toprule
Method & Objective & Extra signal & Stops when & Must set\\
\midrule
\textbf{F2R} (ours) & $\mathrm{Acc}$ vs.\ $\mathbb{E}[T]$ & --- & $X_t\in\{X_s\}_{s<t}$ & \textbf{---}\\
\addlinespace
\multicolumn{5}{@{}l}{\underline{\emph{Test-time scaling}}}\\
self-consistency \citeyearpar{wang2023selfconsistency} & $\mathrm{Acc}$ at fixed $N$ & --- & $t=N$ & $N$\\
best-of-$N$ \citeyearpar{cobbe2021gsm8k} & $\mathrm{Acc}$ at fixed $N$ & verifier scores & $t=N$, best score returned & $N$\\
\addlinespace
\multicolumn{5}{@{}l}{\underline{\emph{Adaptive stopping}}}\\
AC \citeyearpar{aggarwal2023adaptive} & $\mathrm{Acc}$ vs.\ $\mathbb{E}[T]$ & --- & $\Pr(\text{leader holds}\mid\text{counts})>C$ & $C$\\
ESC \citeyearpar{li2024esc} & $\mathrm{Acc}$ vs.\ $\mathbb{E}[T]$ & --- & $X_{(m-1)w+1}=\cdots=X_{mw}$ & $w$\\
difficulty \citeyearpar{wang2025penny} & $\mathrm{Acc}$ vs.\ $\mathbb{E}[T]$ & difficulty estimate $\hat d_q$ & $t=k(\hat d_q)$ & schedule $k(\cdot)$\\
reasoning \citeyearpar{wan2025rasc} & $\mathrm{Acc}$ vs.\ $\mathbb{E}[T]$ & path-quality scores & weighted agreement $>\tau$ & $\tau$, scorer\\
confidence \citeyearpar{aghazadeh2025cges} & $\mathrm{Acc}$ vs.\ $\mathbb{E}[T]$ & self-reported confidence & $\mathrm{conf}(\text{leader})>\tau$ & $\tau$\\
\addlinespace
\multicolumn{5}{@{}l}{\underline{\emph{Stopping with guarantees}}}\\
Bayesian \citeyearpar{huang2026bayesian} & recover $a_1$ & prior over $p$ & $\Pr(a_1\mid\text{counts})>\tau$ & prior, $\tau$\\
certified \citeyearpar{ota2026cite} & certify $a_1$ at level $\alpha$ & --- & sequential test rejects at $\alpha$ & $\alpha$\\
\bottomrule
\end{tabular}
\caption{Methods for deciding when to stop sampling, grouped as in Section~\ref{sec:related}.
$X_t$ is the $t$-th sampled answer and $a_1$ the modal answer of the model's answer
distribution, as in Section~\ref{sec:method}.}
\label{tab:related}
\end{table*}

\paragraph{Stopping with guarantees.}
A parallel line derives guarantees rather than heuristics. Bayesian formulations exploit
prior information \citep{huang2026bayesian,wan2025beacon}, asymptotically optimal rules identify the modal answer
\citep{huang2026bayesian,feng2025optimalsc}, and anytime-valid formulations
certify at a prescribed error level that a given answer is the unique mode of the model's
response distribution \citep{cordero2025certified,ota2026cite}.
Most of these methods target the mode, which Table~\ref{tab:related} contrasts with the accuracy-per-rollout objective of everything above them. F2R does not, and Section~\ref{sec:accuracy} analyses and Section~\ref{sec:premise} measure what that costs.

\paragraph{Shortening rollouts.}
A parallel line of work reduces the cost of each rollout rather than the number drawn.
Prompting the model to write terser intermediate steps cuts token use by up to an order of
magnitude at comparable accuracy \citep{xu2025chainofdraft}; compression methods drop
uninformative tokens from a completed chain \citep{xia2025tokenskip} or make chain length a
tunable property of the model itself \citep{ma2025cotvalve}; and
\citet{sui2025overthinking} survey the area. These methods change what a rollout costs.
F2R treats a rollout as atomic and changes only how many are drawn.

\paragraph{Classical probability.}
The stopping time is the waiting time for the first collision in a birthday problem with
unequal probabilities \citep{klamkin1967extensions,diaconis1989coincidences}, whose
asymptotics are classical \citep{flajolet1992birthday}. The quantity that governs the cost,
the chance that two rollouts agree, recurs across fields under many names: the index of coincidence in cryptography \citep{friedman1922index}, Simpson's diversity
index in ecology \citep{simpson1949measurement}, the repeat rate in species sampling
\citep{good1953population}, and the collision entropy in information theory
\citep{renyi1961measures}. Our analysis uses
Poissonization, Newton's inequalities, Chebyshev's sum inequality, and Chernoff bounding
with the Bhattacharyya coefficient, all standard. Viewed as a stopping rule, F2R sits at a
degenerate corner of sequential analysis: the stopping boundary is a repeated observation
rather than a likelihood threshold, which is what removes the tuning.

\section{First-to-Repeat Sampling}
\label{sec:method}

\paragraph{Setup.}
Fix a question with a single final answer that can be compared for equality, such as a numeric result, a multiple-choice option or a short span.
Each rollout produces at most one final answer, and
repeated rollouts are i.i.d.\ draws from the model's answer distribution for that question.
Write $a_1,\dots,a_n$ for the distinct answers the model produces with positive probability,
ordered so that
\[
p_1>p_2\ge\cdots\ge p_n>0,\qquad \textstyle\sum_{i=1}^n p_i=1 .
\]
Thus $a_1$ is the modal answer and $n$ counts the distinct answers, both fixed by the
question and the model rather than chosen by us. The strict inequality $p_1>p_2$ assumes a
unique mode, which is what makes $\mathrm{MAJ}_\infty$ well defined below.

\paragraph{Majority voting.} $\mathrm{MAJ}_k$ draws $k$ rollouts and returns the most
frequent answer, breaking ties uniformly at random. Its limit $\mathrm{MAJ}_\infty$
returns $a_1$.

\paragraph{First-to-repeat.} F2R draws rollouts $X_1,X_2,\dots$ one at a time and stops at
the first rollout whose answer has already been seen:
\begin{equation}
\label{eq:stop}
\mathrm{F2R}=X_T,  T=\min\{t:\, X_t\in\{X_s\}_{s<t}\}.
\end{equation}
It is \emph{bounded}: among any $n+1$ rollouts some answer must repeat, so $T\le n+1$. This holds for a finite answer space; for an unbounded one no finite $n+1$ bound follows. It is
\emph{anytime}: it can be capped at any budget, returning the plurality of the rollouts drawn
so far if no repeat has occurred. And it is \emph{batchable}: drawing $b$ rollouts at a time
and stopping at the first repeat among them returns the same answer as drawing one at a time,
because the index of the first repeat does not depend on where the batch boundaries fall.
Batching therefore trades rollouts for sequential rounds without touching accuracy, which
matters when latency rather than compute binds.

\paragraph{The $m$-th repeat.} The same rule with a different budget: let
$\mathrm{F2R}_m$ draw rollouts until some answer has occurred $m$ times and return it, so
that $\mathrm{F2R}_2$ is F2R and larger $m$ approaches majority voting, because answer $i$ needs
about $m/p_i$ draws to reach $m$ occurrences, so the answer that gets there first is $a_1$
with probability tending to one as $m$ grows.
The integer $m$
trades compute for accuracy, and does so efficiently: at $m{=}5$ the rule becomes
on par with 64-vote majority voting at $11\%$ of its rollouts (Section~\ref{sec:experiments}).

\section{Theory}
\label{sec:theory}

\paragraph{Notation.} Write $q_i=\Pr(\mathrm{F2R}=a_i)$ for the probability that F2R returns
answer $a_i$, and $D$ for the event that F2R and $\mathrm{MAJ}_\infty$ return different
answers, so $\Pr(D)=1-q_1$. Three quantities recur. The first is $\rho=p_2/p_1$, which is
large when the runner-up is competitive. The second is $P_m=\sum_ip_i^m$; in particular
$P_2$ is the probability that two independent rollouts agree. The third is
$G(t)=\prod_i(1+p_it)$, which appears because $e^{-t}G(t)$ turns out to be the probability
that no answer has yet occurred twice at time $t$ in the embedding below.

\subsection{Closed Forms}
\label{sec:exact}

The output law and the expected cost of F2R can both be written in closed form. We embed the sampling process in continuous time, a standard technique known as
Poissonization \citep{mitzenmacher2005probability,barbour1992poisson}.

Let rollouts arrive at the ticks of a rate-1 Poisson process, each carrying an independent
answer drawn from $p$. Read in time order, this sequence is distributed exactly as i.i.d.\
sampling. By Poisson thinning, the arrivals carrying answer $i$ form their own Poisson
process of rate $p_i$, independent across $i$. Answer $i$ therefore occurs for the second
time at a $\Gamma(2,p_i)$ time $S_i$, whose density is $p_i^2te^{-p_it}$ and whose survival
function is $(1+p_it)e^{-p_it}$.

F2R returns the answer whose second occurrence comes first, that is $a_{\arg\min_iS_i}$. So
$q_i$ is the chance that $S_i$ is smallest, obtained by integrating $i$'s density against
the survival of every other answer. For the cost, $k$ draws are all distinct with
probability $k!\,e_k(p)$, where $e_k$ is the $k$-th elementary symmetric polynomial, and
summing over $k$ gives the same integral in a different guise:
\begin{align}
q_i&=\int_0^\infty\!\frac{p_i^2t}{1+p_it}\,e^{-t}G(t)\,dt,\label{eq:exact}\\
\mathbb{E}[T]&=\int_0^\infty\! e^{-t}G(t)\,dt .\label{eq:cost}
\end{align}

Stopping at the $m$-th repeat needs only $\Gamma(m,p_i)$ in place of $\Gamma(2,p_i)$.
Answer $i$ has occurred fewer than $m$ times at time $t$ with probability
$e^{-p_it}E_{m-1}(p_it)$, where $E_{m-1}(x)=\sum_{j<m}x^j/j!$, so
\begin{equation}
\label{eq:mfam}
\mathbb{E}[T_m]=\int_0^\infty e^{-t}\prod_i E_{m-1}(p_it)\,dt ,
\end{equation}
which is \eqref{eq:cost} at $m{=}2$ since $E_1(x)=1+x$. Appendix~\ref{app:exact} gives the
derivations and checks all three formulas against simulation.

\subsection{Agreement and Cost}
\label{sec:bounds}

How often does F2R return the majority answer, and how many rollouts does it use? Both
questions reduce to a fact about races between two answers.

\begin{lemma}[Pairwise race]
\label{lem:race}
Let $a$ and $b$ have $p_a,p_b>0$ and set $u=p_a/(p_a+p_b)$. Then $a$ reaches two
occurrences before $b$  with probability
\begin{equation}
\label{eq:beta}
\beta(u)=\Pr\big(\mathrm{Bin}(3,u)\ge2\big)=u^2(3-2u).
\end{equation}
\end{lemma}

\begin{proof}
Look only at the rollouts landing on $a$ or $b$; each is $a$ independently with probability
$u$. Among the first three of them, some answer occurs at least twice. If one occurs twice
within the first two, the third cannot change which doubled first. So the winner is whichever
answer occurs at least twice in exactly three draws. Nothing here depends on the other
$n-2$ answers.
\end{proof}

Two applications of the lemma give complementary bounds on the agreement. Merging all the
rivals into one answer of mass $1-p_1$ can only make $a_1$'s task harder, and gives
$\beta(p_1)$. Alternatively, F2R returns something other than $a_1$
only if some particular rival doubles first, and
those events can be bounded one at a time.

\begin{theorem}[Agreement]
\label{thm:agree}
For every $n$,
\begin{align*}
q_1&\;\ge\;\max\Big\{p_1^2(3-2p_1),\;
1-\textstyle\sum_{j\ge2}\beta\big(\tfrac{p_j}{p_1+p_j}\big)\Big\}\\
&\;\ge\;1-3\rho(1-p_1)/p_1 .
\end{align*}
\end{theorem}

\begin{proof}
Merging the $n-1$ rivals into a single answer of mass $1-p_1$, two occurrences of any one
rival imply two of the merged answer, so $\{a_1$ doubles first$\}\subseteq
\{\mathrm{F2R}=a_1\}$ and Lemma~\ref{lem:race} gives the first term. For the second, the race
is won by some answer, so $\{\mathrm{F2R}\ne a_1\}=\bigcup_{j\ge2}\{a_j$ doubles before
$a_1\}$, and a union bound with Lemma~\ref{lem:race} applies. The last inequality uses
$\beta(u)\le3u^2$ (Appendix~\ref{app:agree}).
\end{proof}

Neither bound dominates, and the two coincide whenever there is a single rival, since
$\beta(u)+\beta(1-u)=1$. The union bound is tighter when each rival is individually small
relative to $p_1$, including when one answer is far ahead of a fragmented field; the merge
bound is tighter when the runner-up is competitive, and it is all that remains in the diffuse
tail, where the union sum exceeds one and the bound is vacuous.
Turning to cost, the natural scale is $P_2$: if two rollouts agree with probability $P_2$,
one waits about $1/\sqrt{P_2}$ draws for a collision, as in the birthday problem.
That intuition is correct up to a factor of two.

\begin{theorem}[Cost]
\label{thm:cost}
$\mathbb{E}[T]\le 2/\sqrt{P_2}$.
Writing $H_2(p)=-\log P_2$ for the collision entropy, this
is $\mathbb{E}[T]\le2e^{H_2(p)/2}$. In particular $\mathbb{E}[T]\le2/p_1$.
\end{theorem}

\begin{proof}
Set $\kappa=P_2/p_1^2\ge1$. Because $g(x)=(x-\log(1+x))/x^2$ is nonincreasing and
$p_it\le p_1t$,
\[
\log(1+p_it)\;\le\;p_it-\tfrac{p_i^2}{p_1^2}\big(p_1t-\log(1+p_1t)\big),
\]
and summing over $i$ gives $\log G(t)\le t-\kappa(p_1t-\log(1+p_1t))$. Substituting into
\eqref{eq:cost} and writing $x=p_1t$ leaves $\mathbb{E}[T]\le B(\kappa)/p_1$ with
$B(\kappa)=\int_0^\infty(1+x)^\kappa e^{-\kappa x}dx$. Finally $\sqrt{\kappa}B(\kappa)$ is
nonincreasing with $B(1)=2$, so $\mathbb{E}[T]\le2/(p_1\sqrt{\kappa})=2/\sqrt{P_2}$. The two
monotonicity claims are derivative computations (Appendix~\ref{app:cost}).
\end{proof}

The tail is geometric as well, which matters because it means a budget cap is never really
binding.

\begin{proposition}[Geometric tail]
\label{prop:tail}
$\Pr(T>k)\le(1-P_2)^{k-1}$ for every $k\ge1$.
\end{proposition}

The proof (Appendix~\ref{app:tail}) shows that the continuation probability $\Pr(T>k)/\Pr(T>k-1)$ is
nonincreasing, using Newton's inequalities for the real-rooted polynomial $\prod_i(x+p_i)$,
and that it equals $1-P_2$ at $k{=}2$. At $P_2=0.2$ a cap of 64 rollouts is reached with
probability below $10^{-6}$, so the cap can be fixed once and never revisited. This is what makes the rule
parameter-free in practice and not only in principle.

\subsection{Where the Accuracy Gap Lives}
\label{sec:accuracy}

Let $C$ be the correct answer, with $r_j=\Pr(C=a_j)$ arbitrary and $C$ independent of the
rollouts. F2R and majority voting can only differ in accuracy on questions where they return
different answers, which gives an identity:

\begin{equation}
\label{eq:gap}
\mathrm{Acc}_\infty-\mathrm{Acc}_{\mathrm{F2R}}=\Pr(D)(q^+-q^-)
\end{equation}
where $\mathrm{Acc}_\infty$ and $\mathrm{Acc}_{\mathrm{F2R}}$ are the two accuracies, $q^+=r_1$ and $q^-=\frac1{1-q_1}\sum_{j\ge2}q_jr_j$ are how often each rule is right
when they disagree.

The gap is therefore a product of two things: how often the rules disagree, and how much it
costs when they do. Theorem~\ref{thm:agree} controls the first, since
$\Pr(D)\le3\rho(1-p_1)/p_1$ vanishes as one answer takes over. The second depends on the
model's correctness rather than on the stopping rule, and nothing here constrains it: it is
small only if the leading candidates are about equally likely to be right.
Section~\ref{sec:premise} measures both, and finds the gap is small because disagreements
are rare, not because they are cheap.
One adjustment matters in practice. A rollout that yields no parseable answer still consumes
budget but can never form a repeat. If this happens with probability $\pi$ then Wald's
identity gives $\mathbb{E}[T]=\mathbb{E}[A]/(1-\pi)$, where $A$ counts answer-producing
rollouts, so Theorem~\ref{thm:cost} becomes
$\mathbb{E}[T]\le2/\big((1-\pi)\sqrt{P_2}\big)$.

Appendix~\ref{app:validate} and Figure~\ref{fig:validate_theory} check the closed forms against the
measured cost and agreement.

\section{Experiments}
\label{sec:experiments}

\paragraph{Setup.} We evaluate on 15 benchmarks in three groups.
\emph{Math}: AIME 2024, AIME 2025, BRUMO 2025 and HMMT November 2025.
\emph{Text}: GPQA-Diamond \citep{rein2023gpqa}, SuperGPQA \citep{supergpqa2025}, MMLU-Pro
\citep{wang2024mmlupro}, MedQA \citep{jin2021medqa} and MuSR \citep{sprague2024musr}.
\emph{Vision}: InfographicVQA \citep{mathew2022infographicvqa}, OCRBench
\citep{liu2024ocrbench}, SlideVQA \citep{tanaka2023slidevqa}, TextVQA
\citep{singh2019textvqa}, ChartQAPro \citep{masry2025chartqaprodiversechallengingbenchmark} and VizWiz
\citep{gurari2018vizwiz}. The text benchmarks are multiple choice, so the answer set is
bounded by construction; the math and vision benchmarks are free-form, and their answer
sets are open. Eight open-weight models from 4B to 120B parameters are used where
applicable per benchmark, giving 96 model and benchmark pairs and 4{,}405 questions.
They span four model families, Qwen3, Qwen3.5, DeepSeek and gpt-oss, and three
architectures: dense transformers, sparse mixture-of-experts, and mixture-of-experts with
hybrid attention (Appendix~\ref{app:expdetails}).
All models use their provider's recommended decoding settings, which is the configuration a
practitioner would deploy; six of the eight are at temperature $1.0$, so the concentration
we report is not an artifact of low-temperature sampling.
For every question we draw 64 rollouts once and compute all methods from the same 64, so the
methods differ only in aggregation. \emph{pass@1} is the mean accuracy over all 64 rollouts.
\emph{F2R} and $\mathrm{F2R}_m$ average 400 random permutations of the 64, scanning each
until the stopping condition.  $\mathrm{MAJ}_k$ for $k<64$ averages 400 random subsamples of
size $k$ with plurality vote and uniform tie-breaking, and $\mathrm{MAJ}_{64}$ is the single
deterministic vote. $\mathrm{MAJ}_{\mathbb{E}[t]}$ gives majority voting F2R's mean stopping index on that model
and benchmark pair, rounded up, so the two are matched in budget pair by pair. Baselines are re-aggregated from the same rollouts:
Adaptive-Consistency with the Beta criterion and thresholds in $\{0.90,0.95,0.98\}$ around
its published default of $0.95$, ESC with aligned non-overlapping windows, CISC \citep{taubenfeld2025cisc} and DSC \citep{wang2025penny}. All
averages are per model and benchmark pair, with paired bootstrap confidence intervals over questions.

Section~\ref{sec:theory} is stated for $\mathrm{MAJ}_\infty$ while the experiments use
$\mathrm{MAJ}_{64}$. Splitting each question's rollouts in half and comparing the two
pluralities conservatively estimates how often $\mathrm{MAJ}_{64}$ and $\mathrm{MAJ}_\infty$ differ at $5.35\%$ overall, and at $15.3\%$ on the hardest
third (Appendix~\ref{app:majinf}).  Running F2R once in generation order against $\mathrm{MAJ}_{64}$ from a second, independent pool, or using a larger $\mathrm{MAJ}_{128}$ reference, changes F2R's gap to the majority reference only slightly (Appendix~\ref{app:replication}).

\begin{table*}[t]

\centering\small
\setlength{\tabcolsep}{5pt}
\begin{tabular}{@{}rrrrrrrrrr@{}}
\toprule
& \multicolumn{2}{c}{$\mathrm{F2R}_m$} & & & & & \multicolumn{3}{c}{ESC}\\
\cmidrule(lr){2-3}\cmidrule(l){8-10}
$m$ & rollouts & accuracy & $\mathrm{MAJ}_k$ & CISC-V & CISC-P & DSC & $w$ & rollouts & accuracy\\
\midrule
$2$ & $2.64$ & $\mathbf{79.82}$ & $78.20$ & $77.90$ & $78.21$ & $78.53$ & --- & --- & ---\\
$3$ & $4.14$ & $\mathbf{80.37}$ & $79.44$ & $78.96$ & $79.24$ & $80.07$ & $2$ & $4.39$ & $80.28$\\
$4$ & $5.62$ & $\mathbf{80.60}$ & $79.56$ & $79.53$ & $79.72$ & $80.41$ & --- & --- & ---\\
$5$ & $7.10$ & $\mathbf{80.72}$ & $79.94$ & $79.87$ & $80.03$ & $80.63$ & --- & --- & ---\\
$6$ & $8.56$ & $\mathbf{80.79}$ & $80.01$ & $80.15$ & $80.26$ & $80.63$ & $3$ & $9.08$ & $\mathbf{80.79}$\\
$7$ & $9.99$ & $\mathbf{80.85}$ & $80.17$ & $80.35$ & $80.38$ & $80.67$ & --- & --- & ---\\
$8$ & $11.39$ & $\mathbf{80.85}$ & $80.23$ & $80.46$ & $80.53$ & $80.71$ & --- & --- & ---\\
$9$ & $12.76$ & $80.87$ & $80.28$ & $80.58$ & $80.59$ & $80.87$ & $4$ & $13.40$ & $\mathbf{80.88}$\\
$10$ & $14.10$ & $80.88$ & $80.49$ & $80.70$ & $80.65$ & $\mathbf{80.89}$ & $5$ & $17.02$ & $80.88$\\
\midrule
$\mathrm{MAJ}_{64}$ & $64.00$ & $80.89$ & --- & --- & --- & --- & --- & --- & ---\\
\bottomrule
\end{tabular}
\caption{Every method re-aggregated from the same rollouts, at each $\mathrm{F2R}_m$ budget.
$\mathrm{MAJ}_k$ is majority voting with $k$ equal to $\mathrm{F2R}_m$'s rollouts rounded up;
CISC weights the vote by verbalized (V) or P(True) (P) confidence;
DSC is the best of 60 configurations within the budget. ESC is shown at
the window $w$ closest in cost. Bold marks the best accuracy
in each row.}
\label{tab:baselines}
\end{table*}

\begin{figure*}[t]
\centering
\includegraphics[width=\textwidth]{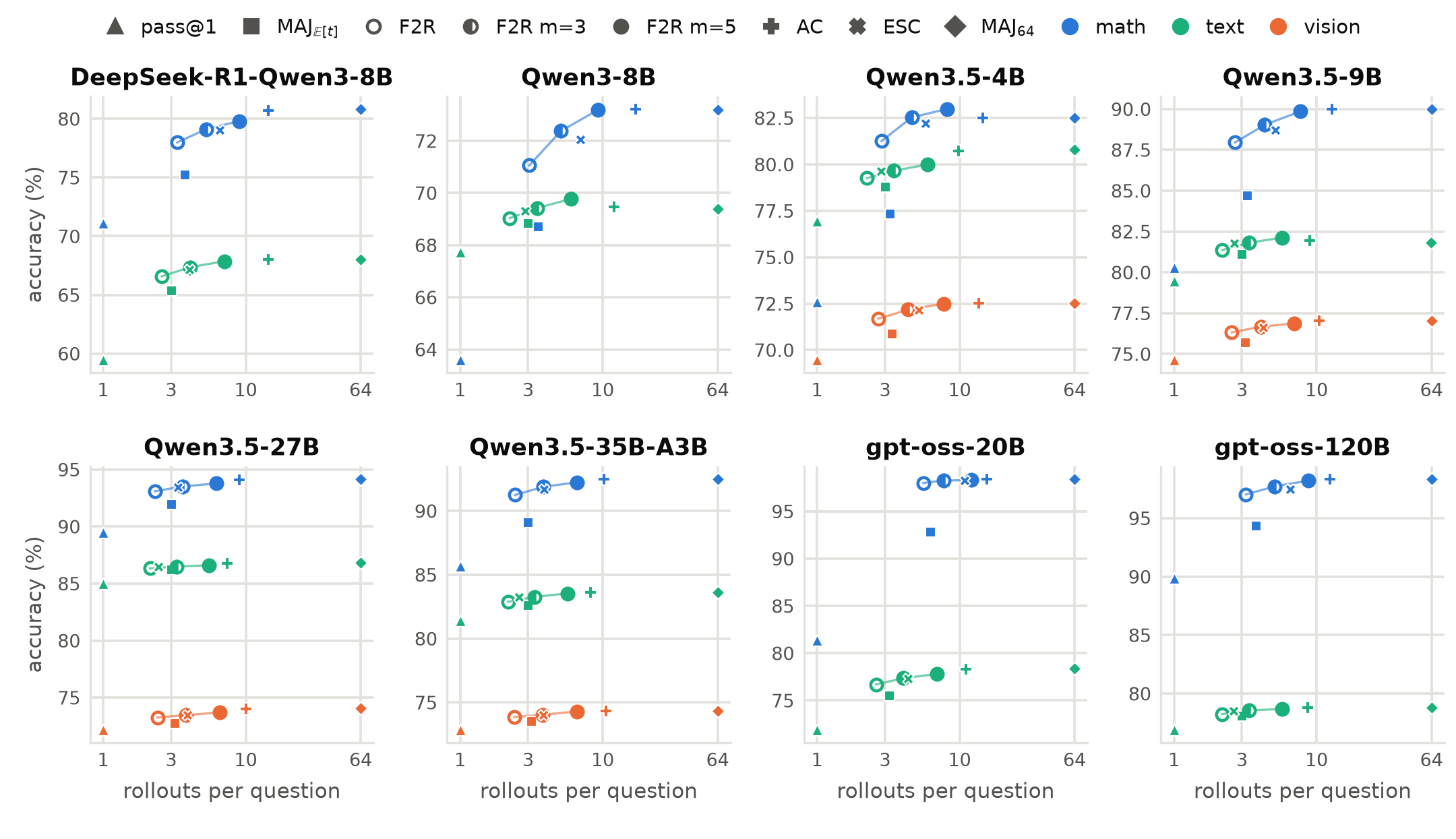}
\caption{Accuracy against rollouts spent, for each model separately and each domain within
it, with no averaging across either. Marker shape gives the method, colour the domain, and
the $x$ axis is logarithmic. F2R is the leftmost point of every frontier.}
\label{fig:frontier}
\end{figure*}

\paragraph{Cost and accuracy of every method.} Figure~\ref{fig:frontier} plots accuracy
against rollouts spent for each model separately, with math, text and vision separated inside
each panel. F2R's mean stopping index runs from $2.29$ rollouts to $3.92$ across the eight
models, its gain over a single rollout from $1.83$ points to $10.06$, and its deficit to
$\mathrm{MAJ}_{64}$ from $0.77$ to $2.05$. The same ordering of methods holds in all
twenty-four model and domain combinations. Appendix~\ref{app:perbench} and Figure~\ref{fig:results} give the corresponding
results for each of the 96 benchmark and model pairs; Table~\ref{tab:baselines} averages over them. A single rollout scores $75.67$ and 64-vote majority
voting $80.89$, so the whole of what voting buys on this suite is $5.22$ points. F2R spends
$2.64$ rollouts and scores $79.82$, recovering $4.15$ of those points. $\mathrm{MAJ}_{3}$
spends more and recovers only $2.53$. ESC recovers $4.61$ at $4.39$ rollouts, and AC between
$5.17$ and $5.22$ at $8.51$ to $13.96$ at $C\in\{0.90,0.95,0.98\}$.

F2R is the only parameter-free adaptive rule operating below three rollouts, and the methods that cost more do not
simply dominate it: majority voting given more rollouts than F2R uses scores lower. The tuned rules buy back most of the gap, but spend three to five times F2R's budget.

\paragraph{Confidence- and difficulty-based baselines.} We also compare against CISC
\citep{taubenfeld2025cisc} and DSC \citep{wang2025penny} on the same rollout pools. For CISC,
confidence signals are obtained by appending its confidence query to each stored rollout and
continuing from that context, without regenerating the reasoning rollouts; we evaluate both its
verbalized (CISC-V) and P(True) (CISC-P) confidence. For DSC we sweep 60 configurations and
report the best within each $\mathrm{F2R}_m$ budget band. $\mathrm{F2R}_m$ has the highest
accuracy among these methods through $m{=}8$, ties DSC at $m{=}9$ and is $0.01$ points below
it at $m{=}10$ (Table~\ref{tab:baselines}). The largest differences are at low budgets: at $m{=}2$,
F2R reaches $79.82\%$ at $2.64$ rollouts against $78.53\%$ for the strongest alternative, and
at $m{=}3$, $80.37\%$ at $4.14$ rollouts against $80.07\%$. On the hardest third at the
$m{=}2$ operating point, F2R reaches $43.05\%$ against $39.59\%$ for the strongest of
majority voting, CISC and DSC.

\begin{table*}[h]
\centering\small
\begin{tabular}{@{}lrrrrrr@{}}
\toprule
& \multicolumn{2}{c}{Easiest third} & \multicolumn{2}{c}{Middle third} & \multicolumn{2}{c}{Hardest third}\\
\cmidrule(lr){2-3}\cmidrule(lr){4-5}\cmidrule(lr){6-7}
& rollouts & accuracy & rollouts & accuracy & rollouts & accuracy\\
\midrule
pass@1 & $1.00$ & $100.00$ & $1.00$ & $94.43$ & $1.00$ & $33.40$\\
\midrule
$\mathrm{F2R}$ & $\mathbf{2.00}$ & $\mathbf{100.00}$ & $\mathbf{2.14}$ & $\mathbf{98.89}$ & $\mathbf{3.85}$ & $\mathbf{43.05}$\\
$\mathrm{F2R}_3$ & $3.01$ & $100.00$ & $3.25$ & $99.45$ & $6.26$ & $44.56$\\
$\mathrm{F2R}_4$ & $4.01$ & $100.00$ & $4.34$ & $99.60$ & $8.67$ & $45.30$\\
$\mathrm{F2R}_6$ & $6.01$ & $100.00$ & $6.54$ & $99.68$ & $13.30$ & $45.97$\\
\midrule
$\mathrm{MAJ}_{3}$ & $3.00$ & $100.00$ & $3.00$ & $98.56$ & $3.00$ & $37.73$\\
$\mathrm{MAJ}_{4}$ & $4.00$ & $100.00$ & $4.00$ & $98.83$ & $4.00$ & $39.46$\\
$\mathrm{MAJ}_{8}$ & $8.00$ & $100.00$ & $8.00$ & $99.60$ & $8.00$ & $42.87$\\
$\mathrm{MAJ}_{10}$ & $10.00$ & $100.00$ & $10.00$ & $99.65$ & $10.00$ & $43.67$\\
$\mathrm{MAJ}_{64}$ & $64.00$ & $100.00$ & $64.00$ & $99.68$ & $64.00$ & $46.46$\\
\midrule
ESC $w{=}2$ & $2.01$ & $100.00$ & $2.38$ & $99.35$ & $9.11$ & $44.32$\\
AC $C{=}0.95$ & $4.05$ & $100.00$ & $5.65$ & $99.67$ & $24.43$ & $46.44$\\
\bottomrule
\end{tabular}
\caption{Questions split into thirds by pass@1, a partition of the suite.}
\label{tab:slices}
\end{table*}

\paragraph{Results by question difficulty.} Table~\ref{tab:slices} splits the suite into
thirds by pass@1. The full comparison with Adaptive-Consistency \citep{aggarwal2023adaptive} at matched cost, with $\mathrm{F2R}_m$ up to $m{=}10$ on the hardest third, is in Appendix~\ref{app:acsweep}. The easiest third is already settled: pass@1 scores $100.00$ and no method
improves on it. On the middle third, majority voting adds $5.25$ points over a single rollout,
and on the hardest third $13.06$.

Within each column, the arms can be compared at matched cost. On the hardest third, F2R spends
$3.85$ rollouts and scores $43.05$, where $\mathrm{MAJ}_{4}$ spends more and scores $39.46$;
$\mathrm{F2R}_4$ spends $8.67$ and scores $45.30$, where $\mathrm{MAJ}_{10}$ spends $10.00$
and scores $43.67$. On the middle third $\mathrm{F2R}_3$ exceeds $\mathrm{MAJ}_{4}$ by
$0.62$ $[0.52,0.73]$, and on the hardest it exceeds
$\mathrm{MAJ}_{8}$, which spends more, by $1.69$ $[0.92,2.61]$.

Stopping at a repeat therefore beats spending the same budget on a fixed number of votes, and by more as the questions get harder.

\paragraph{How much is left on the table?} We compare F2R against the best fixed per-question allocation of the same total budget. Given every question's 64 rollouts, an
oracle picks a per-question budget $k_q\ge2$, subject to $\sum_qk_q$ fixed at F2R's spend, so
as to maximise the number of questions $\mathrm{MAJ}_{k_q}$ answers correctly. The floor of
two matches F2R's own minimum, since forming a repeat takes at least two draws. The problem
is solved exactly by Lagrangian decomposition. Spending the same budget uniformly scores
$76.59$, so the oracle's advantage over uniform is $2.38$ points, and F2R captures $77\%$ of
it while deciding online (Table~\ref{tab:oracle}).

The residual gap is $0.54$ points and lies on the hardest third, where the oracle gives more
than the floor to only $36\%$ of questions and concentrates its budget on the ones that are
winnable at all. F2R exceeds it on the middle third, where almost the whole budget goes on
the floor and the oracle is pinned near $\mathrm{MAJ}_2$, which must answer after two draws
even when they disagree; F2R draws a third. The oracle therefore bounds budget-allocated
majority voting, not adaptive rules in general.

\begin{table}[h]
\centering \small
\begin{tabular}{@{}l@{~~}r@{~~}r@{~~}r@{~~}r@{}}
\toprule
& Uniform & F2R & Oracle & Captured\\
\midrule
All questions & $76.59$ & $78.43$ & $78.97$ & $77\%$\\
Easiest third & $100.00$ & $100.00$ & $100.00$ & ---\\
Middle third & $96.29$ & $99.07$ & $97.16$ & exceeds\\
Hardest third & $33.33$ & $36.20$ & $38.44$ & $56\%$\\
\bottomrule
\end{tabular}
\caption{Accuracy at a fixed total budget equal to F2R's mean cost, per question, with every
allocation spending at least two rollouts. \emph{Captured} is F2R's share of the oracle's
gain over uniform; on the middle third F2R exceeds the oracle, which must fix its budget.}
\label{tab:oracle}
\end{table}

\paragraph{The shape of the answer distributions.} Table~\ref{tab:distinct} counts how many
distinct answers each question produces across its 64 rollouts. Between $38\%$ and $53\%$ of
questions produce exactly one, depending on the domain, and the median question produces one
or two, with a median split-half estimate of $0.985$ for the top answer's probability. Math
is the exception in the tail: $35\%$ of its questions produce five or more distinct answers,
against $5.6\%$ for text. A repeat therefore arrives after very few draws.

\begin{table}[h]
\centering \small
\begin{tabular}{@{}lrrrrrr@{}}
\toprule
& \multicolumn{5}{c}{Distinct answers} & \\
\cmidrule(lr){2-6}
& $1$ & $2$ & $3$ & $4$ & $\ge5$ & mean\\
\midrule
Math & $38.3$ & $13.0$ & $8.1$ & $5.3$ & $35.3$ & $5.70$\\
Text & $48.4$ & $27.6$ & $12.2$ & $6.2$ & $5.6$ & $1.99$\\
Vision & $52.7$ & $15.8$ & $7.0$ & $4.4$ & $20.1$ & $4.53$\\
\midrule
All & $47.6$ & $20.5$ & $9.6$ & $5.4$ & $16.8$ & $3.63$\\
\bottomrule
\end{tabular}
\caption{Percentage of questions by number of distinct answers among 64 rollouts.
Mean in the last column.}
\label{tab:distinct}
\end{table}

\paragraph{Where the accuracy gap comes from.}
\label{sec:premise}
Equation~\eqref{eq:gap} writes the gap as a product: how often F2R and the plurality
disagree, times how much worse F2R's answer is when they do. Table~\ref{tab:premise}
measures both on the $40\%$ of questions with more than one effective answer, bucketed by
$1/\hat P_2$, which unlike $\hat p_2/\hat p_1$ registers a third contender.
Disagreements stay costly even where answers compete. The plurality is more likely correct
than the F2R-weighted average of its rivals by $53$ accuracy points in the least competitive
bucket and still by $13$ points $[7.1,19.4]$ in the most, and every interval excludes zero.
What keeps the aggregate deficit small is that the two factors move in opposite directions:
$\Pr(D)$ climbs from $0.026$ to $0.499$ across the buckets as $r_1-q^-$ falls broadly from
$53$ to $13$. The rules diverge most often where diverging matters least.

\begin{table}[t]
\centering \small
\setlength{\tabcolsep}{4pt}
\begin{tabular}{@{}lrrrr@{}}
\toprule
$1/\hat P_2$ & share & $\Pr(D)$ & $r_1-q^-$ & \#$\{\hat p_j\!\ge\!0.1\}$\\
\midrule
$1.05$--$1.5$ & $35.6$ & $0.026$ & $+53.2$ & $1.33$\\
$1.5$--$2$ & $22.5$ & $0.158$ & $+31.4$ & $1.92$\\
$2$--$3$ & $19.4$ & $0.302$ & $+12.9$ & $2.20$\\
$3$--$5$ & $10.4$ & $0.392$ & $+15.5$ & $2.77$\\
$>5$ & $12.1$ & $0.499$ & $+13.2$ & $2.32$\\
\midrule
all & $100$ & $0.204$ & $+31.7$ & $1.90$\\
\bottomrule
\end{tabular}
\caption{The two factors of Equation~\eqref{eq:gap} on the $1{,}766$ questions with more
than one effective answer. $\Pr(D)$ is how often F2R and the plurality differ, and $r_1-q^-$ is
the accuracy lost when they do.}
\label{tab:premise}
\vspace{-8pt}%
\end{table}

\subsection{Frontier Models and Open-Ended Outputs}
\label{sec:newmodels}

\paragraph{Frontier models.} We evaluate F2R on three frontier models, Qwen3.8-27B,
Qwen3.8-Flash-Next and GLM-5.3-Flash, across all datasets (Table~\ref{tab:newmodels}). F2R
uses $2.27$ rollouts and reaches $93.14\%$, against $93.59\%$ for $\mathrm{MAJ}_{64}$. At
matched expected cost it exceeds fixed-budget majority voting by $0.46$ points, and the
difference is positive for each model: $+0.86$ for GLM-5.3-Flash, $+0.32$ for Qwen3.8-27B and
$+0.23$ for Qwen3.8-Flash-Next. Increasing $m$ closes the remaining gap: $m{=}3$ is $0.15$
points below $\mathrm{MAJ}_{64}$ and $m{=}5$ within $0.05$.

\begin{table}[h]

\centering\small
\begin{tabular}{@{}lrrr@{}}
\toprule
Method & Rollouts & Accuracy & vs.\ $\mathrm{MAJ}_{64}$\\
\midrule
pass@1 & $1.00$ & $88.63$ & $-4.96$\\
\textbf{F2R} ($m{=}2$) & $\mathbf{2.27}$ & $\mathbf{93.14}$ & $\mathbf{-0.45}$\\
{}$\mathrm{MAJ}_{3}$ & $3.00$ & $92.68$ & $-0.91$\\
F2R $m{=}3$ & $3.47$ & $93.44$ & $-0.15$\\
F2R $m{=}4$ & $4.68$ & $93.50$ & $-0.09$\\
F2R $m{=}5$ & $5.86$ & $93.54$ & $-0.05$\\
$\mathrm{MAJ}_{64}$ & $64.00$ & $93.59$ & ---\\
\bottomrule
\end{tabular}
\caption{Qwen3.8-27B, Qwen3.8-Flash-Next and GLM-5.3-Flash over the main suite.}
\label{tab:newmodels}
\vspace{-6pt}%
\end{table}

\paragraph{Open-ended outputs.} On open-ended outputs F2R requires an equivalence
relation in place of string match. On text-to-SQL \citep[BIRD;][]{li2023bird} we use 100
BIRD-dev questions (moderate and challenging only, all 11 databases) with the same three
models and 64 rollouts per question per model. The repeat key is the canonicalised execution
result set of the predicted query: the models write about $37$ distinct SQL strings per
question that execute to only about $2.2$ distinct result sets, whereas AST normalisation
still sees $3.8$ distinct keys per question. Queries that error, time out or return an empty
result consume budget and can never repeat. The equivalence key is computed without access to the gold answer; correctness is evaluated separately by BIRD execution accuracy against the gold query. F2R recovers $60\%$ of $\mathrm{MAJ}_{64}$'s gain
over pass@1 at $2.37$ rollouts and exceeds matched-budget majority voting by $0.33$ points
$[0.16,0.53]$, positive for all three models ($+0.40$ Qwen3.8-27B, $+0.30$
Qwen3.8-Flash-Next, $+0.29$ GLM-5.3-Flash; Table~\ref{tab:bird}). The answer space is more
diffuse than on the main suite, with $31$--$49\%$ of questions unanimous against $47.6\%$,
so the gap to $\mathrm{MAJ}_{64}$ is larger, but the ordering of methods is unchanged.

\begin{table}[t]

\centering\small
\begin{tabular}{@{}lrrr@{}}
\toprule
Method & Rollouts & Accuracy & vs.\ $\mathrm{MAJ}_{64}$\\
\midrule
pass@1 & $1.00$ & $59.24$ & $-3.09$\\
\textbf{F2R} ($m{=}2$) & $\mathbf{2.37}$ & $\mathbf{61.08}$ & $\mathbf{-1.25}$\\
{}$\mathrm{MAJ}_{3}$ & $3.00$ & $60.75$ & $-1.58$\\
F2R $m{=}3$ & $3.70$ & $61.34$ & $-0.99$\\
{}F2R $m{=}4$ & $5.04$ & $61.52$ & $-0.81$\\
F2R $m{=}5$ & $6.36$ & $61.65$ & $-0.68$\\
F2R $m{=}10$ & $12.95$ & $61.85$ & $-0.48$\\
$\mathrm{MAJ}_{64}$ & $64.00$ & $62.33$ & ---\\
\bottomrule
\end{tabular}
\caption{BIRD text-to-SQL with execution-result matching, Qwen3.8-27B, Qwen3.8-Flash-Next and GLM-5.3-Flash.}
\label{tab:bird}
\end{table}

\subsection{Ablation: Which Repeats Count}
\label{sec:ladder}

F2R accepts a repeat wherever it falls in the sequence. Rules that require the two matching
rollouts to occupy particular positions are more accurate, but only because they are more
expensive: both cost and accuracy rise as the rule becomes stricter, so comparing accuracies
alone settles nothing. Table~\ref{tab:ladder} therefore charges each rule (details in the caption) for what it spends,
comparing it against majority voting at its own budget. The advantage over majority voting
falls monotonically as the restriction tightens, from $1.62$ points when any pair counts to
$0.13$ when only the first two do. Accepting a repeat anywhere is what buys the efficiency,
not accepting one at all.

\begin{table}[t]
\centering \small
\begin{tabular}{@{}lrrr@{}}
\toprule
Stopping pair & rollouts & $k$ & vs.\ $\mathrm{MAJ}_k$\\
\midrule
First two only & $15.56$ & $16$ & $+0.13$\\
Aligned pair & $4.39$ & $6$ & $+0.72$\\
Adjacent pair & $3.60$ & $4$ & $+1.25$\\
\textbf{Any pair (F2R)} & $\mathbf{2.64}$ & $3$ & $\mathbf{+1.62}$\\
\bottomrule
\end{tabular}
\caption{ Each rule returns an answer seen twice; rules differ in which pair of rollouts counts. \emph{First two only}: rollouts 1 and 2 (else $\mathrm{MAJ}_{64}$). \emph{Aligned pair}: two in the same aligned block of two (ESC, $w{=}2$). \emph{Adjacent pair}: two consecutive rollouts. \emph{Any pair}: F2R. Each rule is compared with $\mathrm{MAJ}_k$ at the smallest measured budget $k$ no less than its own cost.}
\label{tab:ladder}
\end{table}

\section{Conclusion}

First-to-repeat sampling replaces the fixed budget of self-consistency with the first
collision among sampled answers. It has nothing to tune, and it is exactly analysable: its
output law and expected cost are one-dimensional integrals, it has expected cost at most
$2/\sqrt{P_2}$ rollouts with a geometric tail, and it returns the majority answer with
probability at least $\max\{p_1^2(3-2p_1),\,1-3\rho(1-p_1)/p_1\}$.

On 15 benchmarks and 8 models it stops after $2.64$ rollouts and captures $79.5\%$ of the
accuracy that 64-vote majority voting adds over a single rollout. Majority voting given
three rollouts captures $48\%$. Stopping at the fifth repeat is on par with the 64-vote result at a ninth of its cost.

\section*{Acknowledgments}
This work was supported by a Tel Aviv University
Center for AI and Data Science (TAD) grant and
by the Blavatnik Family foundation. This research
was also supported by the Ministry of Innovation,
Science \& Technology ,Israel (1001576154) and
the Michael J. Fox Foundation (MJFF-022407). The contribution of the first author is part of a PhD thesis research conducted at Tel Aviv University.

\section*{Limitations}

\paragraph{The model of sampling.} The analysis conditions on a fixed per-question answer
distribution and treats rollouts as i.i.d.; correlated sampling is outside it.

\paragraph{Scope.} F2R needs answers that can be compared for equality, so a repeat is
well defined. Tasks whose answer space is effectively unbounded, such as code generation,
proofs or long-form writing, are outside it: collisions become rare, the stopping time drifts
toward the cap, and the rule degenerates into full sampling. The cost already creeps in that
direction within our suite, from $2.29$ rollouts on multiple-choice text to $3.18$ on
free-form math. Semantic-equivalence matching would widen the applicable range, as execution-result matching on text-to-SQL does (Section~\ref{sec:newmodels}).

\paragraph{Answer matching.} On the main suite, all methods compare final answers by normalised string match. Two
correct answers written differently count as a disagreement, and we do not analyse how such
errors interact with a rule that stops at the first match.

\paragraph{What the benchmarks can show.} A third of our questions are answered correctly by
every method we compare, so averaging over the whole suite understates every difference
between them. F2R trails $\mathrm{MAJ}_{64}$ by $1.07$ accuracy points over all questions but
by $3.41$ on the hardest third. We report difficulty thirds alongside every aggregate for
this reason, and a harder suite would show a larger gap.
The text benchmarks are multiple choice, so a rollout can only land on one of a few options
and a repeat arrives quickly whatever the model does. Cost measured there says little about
tasks with open answer sets; the math and vision groups, and BIRD in Section~\ref{sec:newmodels}, are the evidence for those.

Difficulty thirds
are defined by pass@1, itself one of the compared arms, which biases them mildly toward
questions where single sampling looks weak; any difficulty proxy built from the same rollouts
has this problem.

\section*{Ethics Statement}

This work measures the compute efficiency of an existing inference-time aggregation method on
public benchmarks with open-weight models. Using fewer rollouts per question lowers the
energy cost of test-time scaling. We see no risks specific to this work beyond those of the
underlying models.

\bibliography{camera_ready}

\appendix
\onecolumn

\section{Exact Laws}
\label{app:exact}

Place the rollouts at the arrival times of a rate-1 Poisson process, each carrying an
independent mark drawn from $p$. Write $N(t)$ for the number of arrivals by time $t$. The
marked sequence read in time order is distributed exactly as the i.i.d.\ sampling process, and
by Poisson thinning the per-answer arrival processes are independent Poisson processes of rates
$p_i$; two independent continuous clocks almost surely never ring at the same instant, so the
argument minimizing $S_i$ is almost surely unique.

\paragraph{Output law.} With $S_i\sim\Gamma(m,p_i)$ the time of answer $i$'s $m$-th
occurrence,
\begin{align*}
q_i^{(m)}=\int_0^\infty\!\frac{p_i^mt^{m-1}}{(m-1)!}\,
\frac{e^{-t}\prod_jE_{m-1}(p_jt)}{E_{m-1}(p_it)}\,dt,
\end{align*}
and at $m{=}2$, using $E_1(x)=1+x$ and $\sum_jp_j=1$, this is \eqref{eq:exact}. One checks
$\sum_iq_i^{(m)}=1$ by integration by parts.

\paragraph{Cost.} Two routes give \eqref{eq:cost}. Discretely, $T>k$ exactly when the first
$k$ answers are all distinct, so
\[
\Pr(T>k)=\sum_{i_1,\dots,i_k \text{ all distinct}}p_{i_1}\cdots p_{i_k}=k!\,e_k(p),
\]
and $\mathbb{E}[T]=\sum_{k\ge0}\Pr(T>k)=\sum_{k\ge0}k!\,e_k(p)$. Expanding
$G(t)=\sum_ke_k(p)t^k$ and using $\int_0^\infty t^ke^{-t}dt=k!$ shows this sum equals
$\int_0^\infty e^{-t}G(t)\,dt$.

Continuously, let $\tau_m=\inf\{t:\text{some answer has occurred }m\text{ times by }t\}$, so
that $N(\tau_m)=T_m$: the number of rollouts drawn when the rule stops is the number of
arrivals up to the continuous stopping time. Since $\tau_m\le S_1$ and $S_1$ has finite mean,
$\mathbb{E}[\tau_m]<\infty$, and $N(t)-t$ is a martingale for a rate-1 Poisson process, so
optional stopping gives $\mathbb{E}[T_m]=\mathbb{E}[N(\tau_m)]=\mathbb{E}[\tau_m]$. Finally
$e^{-t}\prod_iE_{m-1}(p_it)$ is the probability that no answer has reached $m$ occurrences by
time $t$, that is $\Pr(\tau_m>t)$, so
$\mathbb{E}[\tau_m]=\int_0^\infty\Pr(\tau_m>t)\,dt$ is \eqref{eq:mfam}.

\paragraph{Numerical check.} For $p=(.5,.3,.2)$ the integrals give
$\mathbb{E}[T_m]=1.0000$, $2.8000$, $4.7766$, $8.8745$ and $q_1^{(m)}=0.5000$, $0.5900$,
$0.6530$, $0.7397$ for $m=1,2,3,5$, each matching Monte Carlo simulation of the discrete
process to three decimals.

\section{Agreement Bounds}
\label{app:agree}

We simplify the union bound of Theorem~\ref{thm:agree}. Since $\beta(u)=u^2(3-2u)\le3u^2$
on $[0,1]$, and $u_j=p_j/(p_1+p_j)\le p_j/p_1$,
\begin{align*}
\sum_{j\ge2}\beta(u_j)
&\;\le\;3\sum_{j\ge2}u_j^2
\;\le\;\frac{3}{p_1^2}\sum_{j\ge2}p_j^2 .
\end{align*}
Because $p_j\le p_2$ for every $j\ge2$,
\begin{align*}
\sum_{j\ge2}p_j^2\;\le\;p_2\sum_{j\ge2}p_j\;=\;p_2(1-p_1),
\end{align*}
and substituting gives
\begin{align*}
\sum_{j\ge2}\beta(u_j)\;\le\;\frac{3p_2(1-p_1)}{p_1^2}\;=\;\frac{3\rho(1-p_1)}{p_1},
\end{align*}
which is the stated form.

\section{Cost Upper Bound}
\label{app:cost}

Two monotonicity claims are used in the proof of Theorem~\ref{thm:cost}.

\paragraph{Step (1): $g(x)=\dfrac{x-\log(1+x)}{x^2}$ is nonincreasing on $x>0$.}
Write $f(x)=x-\log(1+x)$, so that $g=f/x^2$ and
\begin{align*}
g'(x)=\frac{f'(x)\,x-2f(x)}{x^{3}} .
\end{align*}
The sign of $g'$ is the sign of $N(x)=f'(x)\,x-2f(x)$. Using $f'(x)=x/(1+x)$,
\begin{align*}
N(x)=\frac{x^{2}}{1+x}-2x+2\log(1+x),
\end{align*}
which satisfies $N(0)=0$ and
\begin{align*}
N'(x)=\frac{x^{2}+2x}{(1+x)^{2}}-2+\frac{2}{1+x}=-\frac{x^{2}}{(1+x)^{2}}\;\le\;0 .
\end{align*}
Hence $N\le0$ on $x>0$ and $g$ is nonincreasing.

\paragraph{Step (2): $h(\kappa)=\sqrt{\kappa}\,B(\kappa)$ is nonincreasing on
$\kappa\ge1$.}
Recall $B(\kappa)=\int_0^\infty(1+x)^{\kappa}e^{-\kappa x}\,dx$. Substituting
$x=y/\sqrt{\kappa}$,
\begin{align*}
h(\kappa)=\int_0^\infty e^{\varphi_\kappa(y)}\,dy,\qquad
\varphi_\kappa(y)=\kappa\log\!\Big(1+\frac{y}{\sqrt{\kappa}}\Big)-\sqrt{\kappa}\,y .
\end{align*}
Writing $u=y/\sqrt{\kappa}$, differentiation in $\kappa$ gives
\begin{align*}
\partial_\kappa\varphi_\kappa(y)=\log(1+u)-\frac{u(2+u)}{2(1+u)}=:\psi(u).
\end{align*}
Now $\psi(0)=0$ and
\begin{align*}
\psi'(u)=\frac{1}{1+u}-\frac{u^{2}+2u+2}{2(1+u)^{2}}
=-\frac{u^{2}}{2(1+u)^{2}}\;\le\;0,
\end{align*}
so $\psi\le0$, hence $\partial_\kappa\varphi_\kappa\le0$ pointwise and $h$ is
nonincreasing. Finally
\begin{align*}
B(1)=\int_0^\infty(1+x)e^{-x}\,dx=1+1=2 .
\end{align*}

\section{Geometric Tail}
\label{app:tail}

We show the continuation probability of $T$ is nonincreasing. The polynomial $\prod_i(x+p_i)$ has
only real roots, so Newton's inequalities apply to its coefficients $e_k=e_k(p)$:
\begin{align*}
\left(\frac{e_{k-1}}{\binom{n}{k-1}}\right)^{2}
\;\ge\;\frac{e_{k-2}}{\binom{n}{k-2}}\cdot\frac{e_{k}}{\binom{n}{k}} .
\end{align*}
Expanding the binomial coefficients turns this into
\begin{align*}
(k-1)\,e_{k-1}^{2}\;\ge\;k\,e_{k}e_{k-2}\cdot\frac{n-k+2}{n-k+1}\;\ge\;k\,e_{k}e_{k-2},
\end{align*}
which rearranges to
\begin{align*}
\frac{k\,e_{k}}{e_{k-1}}\;\le\;\frac{(k-1)\,e_{k-1}}{e_{k-2}} .
\end{align*}
For distributions with infinite support the inequality follows by truncating to the first
$n$ atoms and letting $n\to\infty$. Since $e_1=\sum_ip_i=1$,
\begin{align*}
\Pr(T>k)=k!\,e_k=\prod_{j=2}^{k}\frac{j\,e_j}{e_{j-1}} ,
\end{align*}
a product of nonincreasing factors whose first is
$2e_2=\big(\sum_ip_i\big)^2-\sum_ip_i^2=1-P_2$. Bounding every factor by the first gives
$\Pr(T>k)\le(1-P_2)^{k-1}$.

\section{Validating the Theory}
\label{app:validate}

\begin{figure}
    \centering
    \includegraphics[width=1\linewidth]{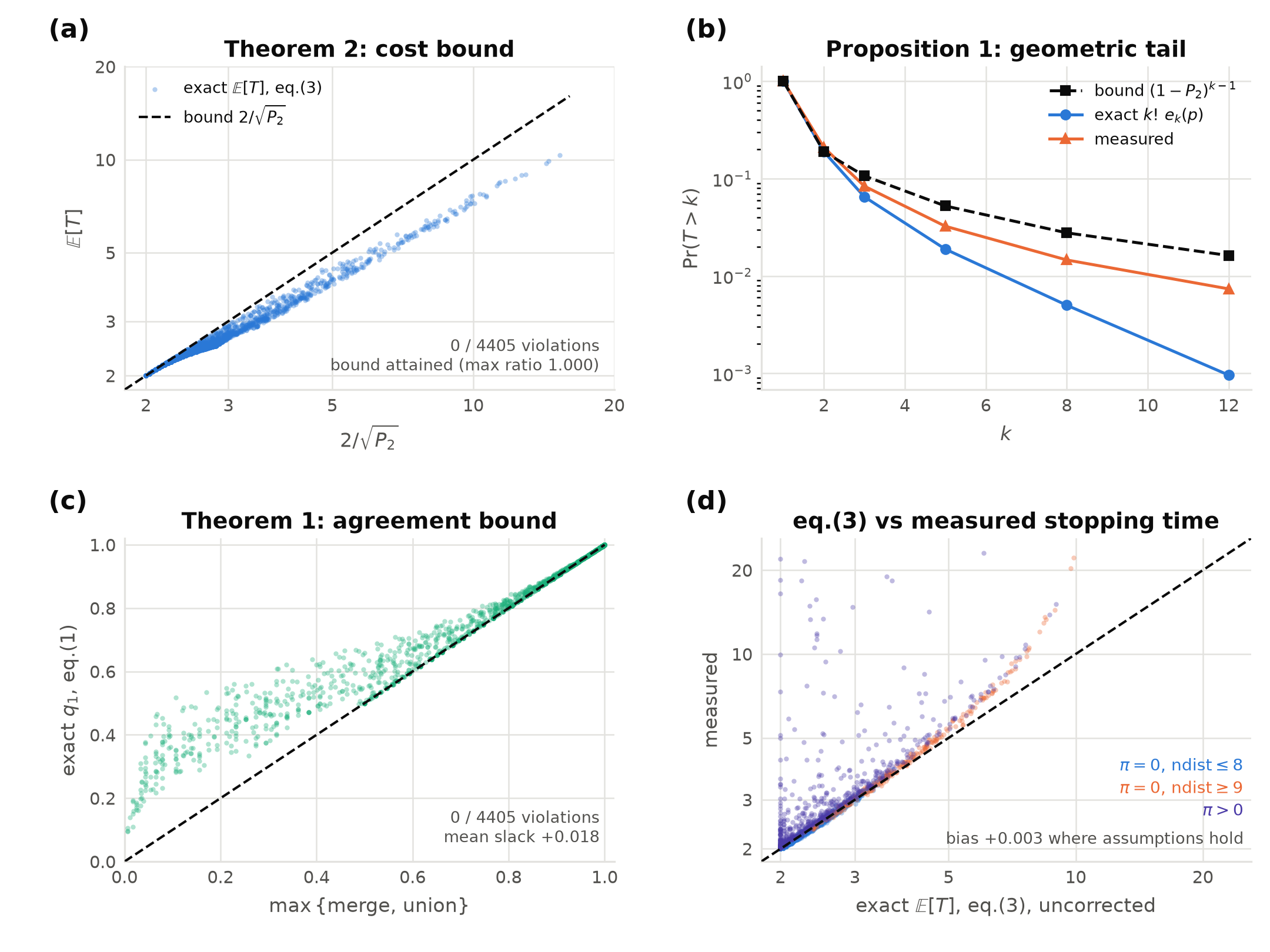}
    \caption{\textbf{Theory against measurement.} Each point is one question; dashed lines are
$y{=}x$ in (a), (c) and (d).
\textbf{(a)} The exact expected stopping time of eq.~\eqref{eq:cost} plotted against the
Theorem~\ref{thm:cost} bound $2/\sqrt{P_2}$, both evaluated on the same empirical answer
distribution, so that any point above the diagonal would falsify the bound.
\textbf{(b)} The survival function $\Pr(T>k)$ under three descriptions: the
Proposition~\ref{prop:tail} bound $(1-P_2)^{k-1}$, the exact tail $k!\,e_k(p)$, and the tail
measured over permutations of the rollouts.
\textbf{(c)} The exact output probability $q_1$ of eq.~\eqref{eq:exact} against the
Theorem~\ref{thm:agree} lower bound $\max\{\text{merge},\text{union}\}$; points below the
diagonal would falsify the bound.
\textbf{(d)} The closed form of eq.~\eqref{eq:cost} against the stopping time actually
observed, split by the two ways a finite pool of rollouts departs from the i.i.d.\ model:
draws that yield no parseable answer ($\pi{>}0$), and pools where many answers occur only
once---an answer seen once in the pool can never repeat, while the i.i.d.\ model allows it
(ndist counts distinct answers among the 64).}
    \label{fig:validate_theory}
\end{figure}

Figure~\ref{fig:validate_theory} places each of the results of Section~\ref{sec:theory} beside
what the rollouts show.

The two bounds hold on every question, and both are attained. The cost bound
$\mathbb{E}[T]\le2/\sqrt{P_2}$ is met with equality wherever a single answer dominates, which
is where most of the suite lies, and loosens as the answer distribution spreads: the largest
ratio of the two sides is $1.000$ and the slack reaches $1.7$ rollouts only above
$1/\hat P_2=6$. The agreement bound of Theorem~\ref{thm:agree} behaves the same way, with mean
slack $0.018$ and a median of zero, so it is not merely valid but tight on the majority of
questions. Neither is violated on any of the 4,405 questions.

The tail bound is loose by construction and the panel shows by how much. It brackets the
measured survival function from above at every $k$, while the exact tail $k!\,e_k(p)$ sits
below the measurement: F2R's own draws are without replacement from a pool of 64 and some of
them yield no answer, both of which slow the arrival of a repeat relative to the i.i.d.\ model.

Panel (d) separates those effects. Where every rollout produced an answer and few of the 64 are singletons, the closed form predicts the measured stopping time with a bias of 0.003 rollouts. The two groups that depart from the line are exactly the two the i.i.d. model does not describe.

\section{Experimental Details}
\label{app:expdetails}

\paragraph{Models.} The eight models are labelled 4B, 9B, 27B, 35B-A3B, Qwen3-8B, DS-8B,
oss-20b and oss-120b, covering four families (Qwen3, Qwen3.5, DeepSeek and gpt-oss) and
three architectures: dense transformers (4B, 9B, 27B, Qwen3-8B, DS-8B), sparse
mixture-of-experts (oss-20b, oss-120b) and mixture-of-experts with hybrid attention
(35B-A3B). Multimodal benchmarks use the four vision-capable models. Math benchmarks use 30
questions per model and the others up to 50 (randomly selected), each with 64 rollouts, giving 96 model and
benchmark pairs and 4{,}405 questions.

\paragraph{Sampling.} Rollouts are drawn at each provider's recommended settings
(Table~\ref{tab:sampling}).
Temperature is $1.0$ for six of the eight models and $0.6$ for the two whose model cards
specify it, so the peakedness we report is not an artefact of low-temperature decoding. The
only setting that varies within a model is the presence penalty for the Qwen3.5 family,
which is $0$ on math and $1.5$ elsewhere.

\begin{table}[h]
\centering\footnotesize
\setlength{\tabcolsep}{3.5pt}
\begin{tabular}{@{}lrrrrr@{}}
\toprule
model & temp. & top-$p$ & top-$k$ & pres. & max tok.\\
\midrule
Qwen3.5-4B & $1.0$ & $0.95$ & $20$ & $0$/$1.5$ & $90$k\\
Qwen3.5-9B & $1.0$ & $0.95$ & $20$ & $0$/$1.5$ & $90$k\\
Qwen3.5-27B & $1.0$ & $0.95$ & $20$ & $0$/$1.5$ & $90$k\\
Qwen3.5-35B-A3B & $1.0$ & $0.95$ & $20$ & $0$/$1.5$ & $90$k\\
gpt-oss-20b & $1.0$ & $1.0$ & --- & $0$ & $90$k\\
gpt-oss-120b & $1.0$ & $1.0$ & --- & $0$ & $90$k\\
DeepSeek-R1-8B & $0.6$ & $0.95$ & --- & $0$ & $90$k\\
Qwen3-8B & $0.6$ & $0.95$ & $20$ & $0$ & $40$k\\
\bottomrule
\end{tabular}
\caption{Sampling parameters. Presence penalty for the Qwen3.5 family is $0$ on math
benchmarks and $1.5$ elsewhere.}
\label{tab:sampling}
\end{table}

\paragraph{Answer extraction.} Every aggregation rule in this paper operates on the
\emph{final answer string} of a rollout, never on its reasoning. Answers are taken from the
final boxed or explicitly labelled span, normalised, and compared by exact match after
normalisation, so two rollouts count as agreeing exactly when their normalised answers are
identical. Normalisation lower-cases, strips whitespace, punctuation and units, and
canonicalises numeric formatting; multiple-choice answers reduce to the option letter. Two
rollouts that reach the same conclusion by different reasoning therefore agree, and a rule
that stops at the first repeat is stopping on answer agreement rather than on reasoning
similarity.

\paragraph{Rollouts without an answer.} A rollout that produces no parseable answer, most
often by reaching the token limit mid-reasoning, consumes a draw but can never form a
repeat. The residual rate is $1.72\%$ overall and is concentrated in one model on the math
benchmarks. Section~\ref{sec:accuracy} gives the correction this implies for
Theorem~\ref{thm:cost}.

\section{How Far $\mathrm{MAJ}_{64}$ Is From $\mathrm{MAJ}_\infty$}
\label{app:majinf}

The theory of Section~\ref{sec:theory} concerns $\mathrm{MAJ}_\infty$, which returns the
modal answer $a_1$, while the experiments use $\mathrm{MAJ}_{64}$. This appendix bounds how
much the substitution costs.

\paragraph{Estimator.} We split each question's 64 rollouts at random into two halves of 32,
take the plurality of each half, and record whether the two pluralities agree. The estimate
averages over random splits and over the uniform tie-breaks used inside each plurality. Write
$d$ for the resulting disagreement rate and $p=\Pr(\mathrm{MAJ}_{32}\ne a_1)$.

Two bounds follow. If the two halves disagree then at least one of them is not $a_1$, so
$d\le 2p$. Conversely, whenever exactly one half is wrong the two disagree, so
$d\ge 2p(1-p)\ge p$ for $p\le\tfrac12$. Together these give
\[
d/2\;\le\;p\;\le\;d ,
\]
and since a plurality over 64 draws errs no more often than one over 32, $d$ also bounds
$\Pr(\mathrm{MAJ}_{64}\ne a_1)$ from above (Table~\ref{tab:majinf}).

\begin{table}[h]
\centering\small
\begin{tabular}{@{}lr@{}}
\toprule
slice & $d$\\
\midrule
all questions & $5.35\%$\\
easiest third & $0.11\%$\\
middle third & $0.65\%$\\
hardest third & $15.29\%$\\
more than one effective answer & $11.72\%$\\
\bottomrule
\end{tabular}
\caption{Disagreement between the pluralities of two disjoint 32-rollout halves of the same 64 rollouts, a conservative estimate of how often $\mathrm{MAJ}_{64}$ differs from $\mathrm{MAJ}_\infty$.}
\label{tab:majinf}
\end{table}

\paragraph{Convergence check.} Measuring instead against $\mathrm{MAJ}_{64}$ directly,
$\Pr(\mathrm{MAJ}_k\ne\mathrm{MAJ}_{64})$ falls from $6.79\%$ at $k=8$ to $4.64\%$, $3.56\%$,
$2.83\%$ and $1.69\%$ at $k=16$, $24$, $32$ and $48$. That series is constrained to vanish at
$k=64$ by construction and is biased downward as $k$ approaches it, so we quote the
split-half estimate instead.

\paragraph{Reading.} The substitution is immaterial where the suite is saturated and
material on the hardest third, which is where the remaining differences between methods live.
Deficits we report against $\mathrm{MAJ}_{64}$ on that third should be read with a
corresponding uncertainty about the target. Appendix~\ref{app:replication} measures it: doubling the reference to $\mathrm{MAJ}_{128}$ moves the hardest-third deficit only from $-3.41$ to $-3.78$ points.

\section{\texorpdfstring{Independent Replication and a Larger Majority Reference}{Independent Replication and a Larger Majority Reference}}
\label{app:replication}

The main protocol evaluates F2R by averaging over permutations of a fixed pool of 64
rollouts, which samples without replacement within each pool, and computes $\mathrm{MAJ}_{64}$
from the same pool, which makes the two estimates dependent. We test both effects with a
second, independent set of 64 rollouts for every question. F2R is run once in the actual
generation order of one pool, with no permutation averaging, and $\mathrm{MAJ}_{64}$ is
computed from the other, independent pool. Removing permutation averaging and the shared pool
changes the F2R--$\mathrm{MAJ}_{64}$ gap by only $0.01$ points ($-1.07$ to $-1.08$) and the
mean stopping cost by $0.01$ rollouts ($2.64$ to $2.63$; Table~\ref{tab:replication}).

\begin{table}[h]

\centering\small
\setlength{\tabcolsep}{3pt}
\begin{tabular}{@{}lrrrr@{}}
\toprule
Evaluation & F2R roll. & F2R acc. & $\mathrm{MAJ}_{64}$ acc. & F2R $-$ $\mathrm{MAJ}_{64}$\\
\midrule
Shared pool, permutation averaging & $2.64$ & $79.82$ & $80.89$ & $-1.07$\\
Sequential F2R, independent $\mathrm{MAJ}_{64}$ & $2.63$ & $79.74$ & $80.82$ & $-1.08$\\
\bottomrule
\end{tabular}
\caption{The main protocol (shared pool, permutation averaging) against a fresh sequential run with $\mathrm{MAJ}_{64}$
from an independent pool.}
\label{tab:replication}
\end{table}

\paragraph{Larger majority reference.}
The theory targets the population mode while the
tables use $\mathrm{MAJ}_{64}$. Combining the two independent 64-rollout pools gives $\mathrm{MAJ}_{128}$,
used here only as a convergence check, not as an estimate of the population mode
(Table~\ref{tab:maj128}). On the hardest third, doubling the majority budget raises its
accuracy by $0.37$ points (95\% CI $[-0.59,+1.41]$), moving F2R's deficit from $-3.41$ to
$-3.78$; over the full suite the change is $0.16$ points. $\mathrm{MAJ}_{64}$ and
$\mathrm{MAJ}_{128}$ select the same answer on $95.1\%$ of hardest-third questions and $98.2\%$
overall. The $15.29\%$ of Appendix~\ref{app:majinf} is therefore a conservative estimate of how often
$\mathrm{MAJ}_{64}$ may differ from the population mode, not a $15$-point uncertainty on the
reported accuracy gap.

\begin{table*}[h]

\centering\small
\begin{tabular}{@{}lrrrrrr@{}}
\toprule
Slice & $\mathrm{MAJ}_{64}$(A) & $\mathrm{MAJ}_{64}$(B) & $\mathrm{MAJ}_{128}$ & $\mathrm{MAJ}_{128}-\mathrm{MAJ}_{64}$(A) & F2R $-$ $\mathrm{MAJ}_{64}$ & F2R $-$ $\mathrm{MAJ}_{128}$\\
\midrule
Full & $80.89$ & $80.82$ & $81.05$ & $+0.16$ & $-1.07$ & $-1.23$\\
Hardest & $46.46$ & $46.60$ & $46.83$ & $+0.37$ & $-3.41$ & $-3.78$\\
\bottomrule
\end{tabular}
\caption{Majority voting on each 64-rollout pool (A, B) and on both combined.}
\label{tab:maj128}
\end{table*}

\clearpage%
\section{Per-Benchmark Results}
\label{app:perbench}

\begin{figure}[!h]
\centering
\includegraphics[width=0.9\textwidth]{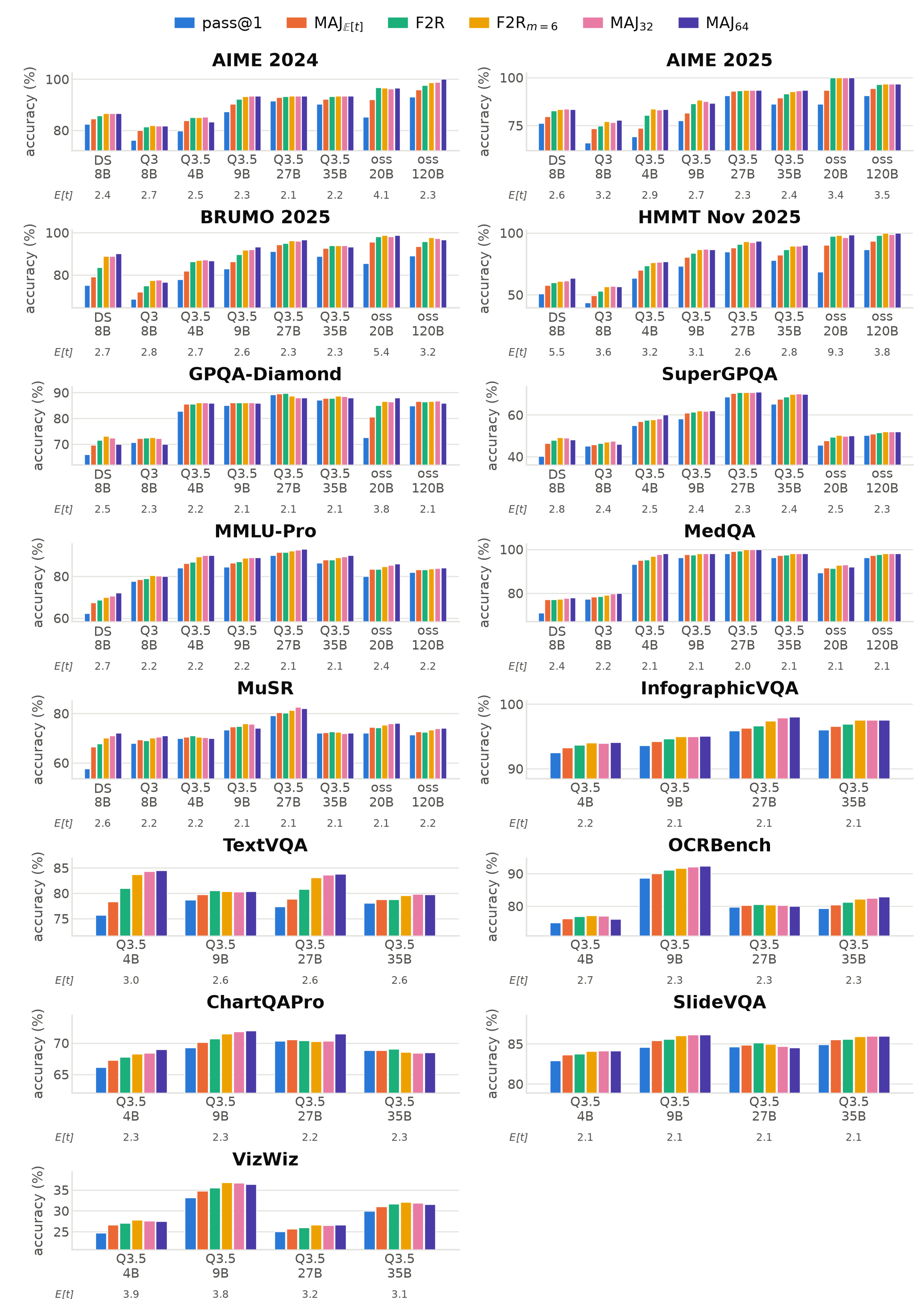}
\caption{%
Accuracy for every benchmark and model. Bars are, in order, pass@1,
$\mathrm{MAJ}_{\mathbb{E}[t]}$, F2R, $\mathrm{F2R}_6$, $\mathrm{MAJ}_{32}$ and
$\mathrm{MAJ}_{64}$, and F2R's mean stopping index is printed beneath each model. Rows are
ordered by domain: math, then text, then vision.}
\label{fig:results}
\end{figure}

\clearpage
\section{\texorpdfstring{Comparison with Adaptive-Consistency at Matched Cost}{Comparison with Adaptive-Consistency at Matched Cost}}
\label{app:acsweep}

We sweep the threshold of Adaptive-Consistency \citep[AC;][]{aggarwal2023adaptive} densely into the low-budget regime and match its rollout cost
to $\mathrm{F2R}_m$, all from the same rollouts. On the easiest and middle thirds the two
methods behave almost identically: the easiest third is saturated at $100\%$, and accuracy
differences on the middle third stay below $0.04$ points across the matched operating points.
The distinction is more visible on the hardest third, where adaptive allocation matters most
(Table~\ref{tab:acsweep}). There, $C{=}0.4$ stops after $2.24$ rollouts but reaches only
$37.39\%$; $C{=}0.5$ spends $3.75$ rollouts, close to F2R's $3.85$, and F2R reaches $43.05\%$
against $42.23\%$ for AC. On this third, across the cost-matched operating points from $m{=}2$ to $m{=}10$,
$\mathrm{F2R}_m$ has higher accuracy at $8$ of $9$, although the differences become small at
larger budgets. Unlike AC, $\mathrm{F2R}_m$ does not require selecting or tuning a confidence
threshold.

\begin{table}[h]

\centering\small
\setlength{\tabcolsep}{4pt}
\begin{tabular}{@{}rrrlrrr@{}}
\toprule
$m$ & F2R rollouts & F2R acc. & Matched AC & AC rollouts & AC acc. & F2R $-$ AC\\
\midrule
$2$ & $3.85$ & $43.05$ & $C{=}0.400$ & $2.24$ & $37.39$ & $+5.66$\\
$2$ & $3.85$ & $43.05$ & $C{=}0.500$ & $3.75$ & $42.23$ & $+0.82$\\
$3$ & $6.26$ & $44.56$ & $C{=}0.748$ & $6.24$ & $44.04$ & $+0.52$\\
$4$ & $8.67$ & $45.30$ & $C{=}0.808$ & $8.69$ & $45.15$ & $+0.15$\\
$5$ & $11.00$ & $45.71$ & $C{=}0.830$ & $10.94$ & $45.56$ & $+0.15$\\
$6$ & $13.30$ & $45.97$ & $C{=}0.875$ & $13.18$ & $45.65$ & $+0.32$\\
$7$ & $15.50$ & $46.21$ & $C{=}0.876$ & $15.75$ & $46.18$ & $+0.03$\\
$8$ & $17.61$ & $46.24$ & $C{=}0.892$ & $17.89$ & $46.27$ & $-0.03$\\
$9$ & $19.65$ & $46.32$ & $C{=}0.918$ & $19.79$ & $46.27$ & $+0.05$\\
$10$ & $21.64$ & $46.41$ & $C{=}0.928$ & $21.65$ & $46.32$ & $+0.09$\\
\midrule
$\mathrm{MAJ}_{64}$ & $64.00$ & $46.46$ & --- & --- & --- & ---\\
\bottomrule
\end{tabular}
\caption{Hardest third: $\mathrm{F2R}_m$ against AC with its threshold $C$ matched to
$\mathrm{F2R}_m$'s rollout cost; the $C{=}0.4$ row is the lower threshold, which spends fewer
rollouts than F2R.}
\label{tab:acsweep}
\end{table}

\end{document}